\documentclass[conference]{IEEEtran}
\IEEEoverridecommandlockouts
\usepackage{cite}
\usepackage{amsmath,amssymb,amsfonts}
\usepackage{algorithmic}
\usepackage{graphicx}
\usepackage{textcomp}
\usepackage{xcolor}
\usepackage{url}
\usepackage{url}
\usepackage{hyperref}

\usepackage{float}
\usepackage{flushend}
\usepackage{lipsum,multicol}
\usepackage{balance}
\usepackage{longtable}
\usepackage{mathtools}
\usepackage{soul}
\usepackage{multirow}

\def\BibTeX{{\rm B\kern-.05em{\sc i\kern-.025em b}\kern-.08em
    T\kern-.1667em\lower.7ex\hbox{E}\kern-.125emX}}
\begin{document}

\title{Towards Empathetic AI: MITI-Guided Evaluation of Large Language Models for Motivational Interviewing}

\IEEEoverridecommandlockouts
\author{\IEEEauthorblockN{1\textsuperscript{st} Vivek Kumar \thanks{\scriptsize \copyright~2026 IEEE. Personal use of this material is permitted. Permission from IEEE must be obtained for all other uses, in any current or future media, including reprinting/republishing this material for advertising or promotional purposes, creating new collective works, for resale or redistribution to servers or lists, or reuse of any copyrighted component of this work in other works.}}
\IEEEauthorblockA{\textit{ADAPT Research Center} \\
\textit{University of Trinity}\\
Dublin, Ireland \\
kumarv4@tcd.ie}
\and
\IEEEauthorblockN{2\textsuperscript{rd} Amlan Basu}
\IEEEauthorblockA{\textit{Biomedical engineering } \\
\textit{University of Glasgow}\\
Glasgow, United Kingdom \\
Amlan.Basu@glasgow.ac.uk} 
\and
\IEEEauthorblockN{3\textsuperscript{nd} Pushpraj Singh Rajawat}
\IEEEauthorblockA{\textit{Department of Psychology} \\
\textit{Barkatullah University}\\
Bhopal, India\\
psr@manoraksha.com}
\and
\IEEEauthorblockN{4\textsuperscript{th} Ashish Kumar Jha}
\IEEEauthorblockA{\textit{Trinity Business School} \\
\textit{University of Trinity}\\
Dublin, Ireland  \\
akjha@tcd.ie}
}

\maketitle

\begin{abstract}
Motivational Interviewing (MI) is an evidence-based counseling approach in which client response patterns through Change Talk (CT), Sustain Talk (ST) and Neutral Talk (NT) reflect the important indicators of the therapeutic session. While prior work has largely focused on utterance-level behavioral coding, session-level CT/ST/NT identification remains underexplored due to the complexity in interpreting ambivalence, therapist influence and behavioral shifts across full MI sessions. This paper introduces \textbf{AnnoMI-STaR}, a session-level expert-annotated MI dataset derived from AnnoMI, containing original MI sessions and corresponding LLM-generated MI sessions, all annotated for CT/ST/NT using a Motivational Interviewing Treatment Integrity (MITI)-informed, Motivational Interviewing Skills Code (MISC)-aligned protocol. Inter-annotator agreement (IAA) on a shared pool of 15 sessions yielded Fleiss'$\kappa = 0.58$, confirming the task is difficult but reliably annotatable. Using this resource, we address two questions: whether LLM-generated MI sessions preserve the motivational orientation of their source MI sessions, and whether contemporary LLMs can approximate expert session-level annotations under session-only and quality-grounded (cues) prompting conditions.  Preservation analysis across 97 training sessions shows that Gemini preserves orientation in 82.5\% of cases while ChatGPT preserves only 54.6\%, revealing model-specific motivational drift. In annotation experiments on a test set comprised of 34 sessions, the best LLM F1-score reaches 49.80 (Grok-3), and providing MI quality as contextual grounding does not consistently improve performance. In several models, cues as a source of domain knowledge degrade agreement, pointing to shortcut reasoning rather than deeper motivational understanding. These findings establish session-level MI annotation as a challenging benchmark for psychotherapy-oriented LLM evaluation and argue for human-in-the-loop oversight before such models are used in clinical dialogue analysis.
\end{abstract}

\begin{IEEEkeywords}
Motivational Interviewing (MI), Large Language Models (LLMs), Psychotherapy, Motivational Interviewing Treatment Integrity (MITI) and AnnoMI. 
\end{IEEEkeywords}

\section{Introduction}
Motivational Interviewing (MI) is a therapeutic client-centered counseling approach designed to enhance intrinsic motivation for behavior change by exploring and resolving ambivalence \cite{miller2012motivational}. MI is widely used in therapeutic settings to support individuals in making changes to their health, behavior and psychosocial well-being \cite{MARTINS2009283}. Central to MI are client speech patterns such as Change Talk (CT), Sustain Talk (ST) and Neutral Talk (NT), which are known to correlate with therapeutic outcomes and are commonly used as indicators of counseling effectiveness.  To systematically analyze MI sessions, established frameworks such as the Motivational Interviewing Skill Code (MISC) \cite{miller2003manual} and the Motivational Interviewing Treatment Integrity (MITI) \cite{MOYERS201636} code provide structured approaches for evaluating therapist behavior and client responses. While these frameworks enable rigorous assessment, their application in practice relies heavily on manual annotation by trained experts. This process is time-consuming, costly and difficult to scale, particularly when assessing MI sessions at a granular level. Moreover, much of the existing computational work has focused on utterance-level classification, which often fails to capture the broader therapeutic direction, contextual dependencies and client ambivalence that unfold across an entire session.

These challenges are especially pronounced at the session-level, where the overall balance of CT, ST and NT reflects the trajectory of the therapeutic interaction rather than isolated conversational turns. Session-level assessment requires a holistic interpretation of dialogue structure, emotional cues and motivational dynamics, making it substantially \textbf{more complex} and \textbf{subjective} than fine-grained coding. As a result, scalable and reliable session-level MI analysis remains underexplored in computational research. Recent advances in large language models (LLMs) have demonstrated strong capabilities in generating and interpreting conversational dialogues, suggesting new opportunities to support the analysis of counseling interactions. However, the application of LLMs in psychotherapy and behavioral health contexts raises important concerns related to clinical validity, interpretability and safety \cite{kumar-etal-2024-unlocking,balloccu-etal-2024-leak}. In particular, the absence of domain-guided evaluation and systematic validation approaches limits the reliable use of LLMs for MI analysis and annotation.

Therefore, to address these problems, this research examines whether MI dialogues can be represented, annotated and interpreted at the session-level using contemporary LLMs under controlled human-in-the-loop conditions, and to what extent. Rather than treating MI analysis as a simple utterance-level coding problem, we focus on the more holistic session-level distinction between CT, ST and NT, where the dominant motivational direction must be inferred from the full therapeutic interaction. This setting is challenging because MI sessions often contain ambivalence, mixed client language, therapist influence and shifts in motivational direction over time and talk-turns.

To this end, we develop an expert MITI-informed and MISC-aligned session-level CT/ST/NT annotation protocol to develop \textbf{AnnoMI-STaR}, a session-level expert-annotated MI dataset derived from AnnoMI. In addition, we further evaluate whether contemporary LLMs can support session-level CT/ST/NT annotation and identification. We further investigate whether psychotherapy interaction quality as knowledge cues provides useful contextual grounding for session-level CT/ST/NT interpretation, or whether such context introduces bias by encouraging models to over-associate high-quality MI with CT and low-quality MI with ST. To structure the study, we formulate the following research questions (RQ):
\begin{itemize}
\item \textbf{RQ1:} What does session-level CT/ST/NT annotation reveal about the difficulty and subjectivity of MI motivational orientation assessment?
\item \textbf{RQ2:} Do LLM-generated MI sessions preserve the session-level motivational orientation of their source MI sessions, and what drift patterns emerge across models?
\item \textbf{RQ3:} Can off-the-shelf LLMs approximate expert session-level CT/ST/NT annotations using definition-guided prompting alone?
\item \textbf{RQ4:} Does providing MI quality as contextual grounding (cue) improve LLM annotation agreement, or does it introduce shortcut reasoning?
\end{itemize}

These RQs allow us to examine LLMs in two complementary roles: first as generators of MI sessions whose motivational orientation may be preserved or distorted, and second as annotators attempting to recover expert session-level CT/ST/NT labels. The contributions of this research are as follows:
\begin{itemize}
\item \textbf{AnnoMI-STaR}: We introduce an expert-annotated session-level talk-type resource, containing original MI sessions and corresponding LLM-generated MI sessions annotated for session-level CT/ST/NT, providing the first publicly available\footnote{\url{https://github.com/vsrana-ai/AnnoMI-STaR}} benchmark for session-level MI orientation research accessible by URL (\url{https://github.com/vsrana-ai/AnnoMI-STaR}).
\item \textbf{Annotation protocol}: We develop a session-level CT/ST/NT annotation protocol, MITI-informed and MISC-aligned.
\item \textbf{MI fidelity preservation analysis}: We analyze whether LLM-generated MI sessions preserve or shift the CT/ST/NT orientation of their parent MI sessions, revealing model-specific preservation and drift patterns.
\item \textbf{LLM evaluation and Bias analysis}: We evaluate contemporary LLMs as session-level CT/ST/NT annotators under session-only and MI quality-grounded settings to show that providing cues does not consistently improve annotation agreement and may introduce shortcut reasoning in sensitive psychotherapy dialogue analysis.
\end{itemize}

\section{Related Work}\label{lit_survey}
Early computational approaches to MI ranged from rule-based behavior classification and multimodal CT detection to deep learning behavioral coding and counselor-side modeling \cite{10.1145/3395035.3425228,tavabi-etal-2021-analysis,10.1145/3536221.3556607,10.1145/3382507.3418853,perez-rosas-etal-2017-predicting}, before the field began integrating LLMs.
For instance, \cite{sun-etal-2024-eliciting} introduced a bilingual dataset and showed that LLMs can be guided to recognize MI skill codes with varying success across languages. In \cite{basar-etal-2024-extent}, researchers evaluated the quality of LLM-generated reflections, emphasizing the limitations of current models in generating contextually appropriate and empathetic responses. Most recently, \cite{sun-etal-2025-rethinking} critically examined how well LLM-generated dialogues align with MI principles, highlighting the need for structured prompting and deeper behavioral modeling. Despite these advances, reliable session-level interpretation of CT, ST and NT remains underexplored \cite{11228771}. Most prior work focuses on utterance-level behavioral coding or generation quality, while less attention has been given to whether the dominant motivational orientation of an entire MI session can be consistently annotated and automatically interpreted. This gap is important because session-level MI analysis requires integrating multiple client turns, therapist responses, ambivalence and shifts in motivation across the dialogue. To address this gap, we focus on expert-informed session-level CT/ST/NT annotation and evaluate whether contemporary LLMs can support this annotation task under controlled prompting conditions. We also examine whether MI quality information provides useful contextual grounding or introduces bias in MI language interpretation.

\section{Dataset and Annotation}\label{data_anno}
This section describes the dataset, session-level annotation setting and considerations involved in constructing expert-informed CT/ST/NT labels for MI sessions.

\subsection{Dataset used and MI Dialogue Generation}
There is an existing scarcity of publicly accessible expert-annotated datasets in the MI domain. Currently, two popular datasets are available: AnnoMI and BiMISC. The first one, the AnnoMI dataset \cite{9746035,fi15030110,10.1007/978-3-031-37249-0_10}, is an expert-annotated dataset of 131 low- and high-quality MI conversations. The utterances are annotated with six fine-grained behavioral codes of clients and therapists. The second dataset, BiMISC, is bilingual (Dutch and English) and annotates each utterance with multiple behavioral codes. AnnoMI has been widely adopted in recent notable studies, making it a suitable choice for this research \cite{sun-etal-2025-rethinking,basar-etal-2025-well,sun-etal-2024-eliciting,hoang-etal-2024-client,sdaih23,10581979}. Thus, we use the AnnoMI dataset, which contains both high- and low-quality MI sessions. While prior work has primarily used AnnoMI for utterance-level behavioral coding, our study focuses on the more holistic problem of session-level MI language annotation. Human-AI collaborative approaches have also been explored for constructing high-quality counselling datasets in related domains \cite{balloccu-etal-2024-ask}, further motivating the use of LLM-assisted generation in our resource development pipeline. The dataset is divided into 97 training sessions and 34 test sessions while preserving representation of high- and low-quality MI sessions. The training split is used for synthetic MI generation and annotation-guidance development, while the held-out test split is used for evaluating LLM agreement with expert-informed session-level CT/ST/NT annotations. We used three contemporary LLMs (ChatGPT, Gemini and DeepSeek) to generate synthetic MI sessions using prompt-based generation, explicitly instructed to adhere strictly to MITI components. To document the synthetic generation component, Table~\ref{tab:generation_prompt} reports the representative \textit{source-grounded MITI-guided generation prompt} used to generate synthetic MI sessions from the training split. This prompt type is selected because the goal is not to generate arbitrary MI dialogues, but to create synthetic sessions anchored in the context and motivational orientation of each original training MI session while encouraging MI-consistent therapist behavior. For each of the 97 training sessions, the original session is provided as the source input and each LLM generates one corresponding synthetic MI session. The synthetic sessions are used for resource development and qualitative inspection, while the downstream LLM annotation experiments are evaluated on the held-out expert-annotated MITI-informed and MISC-aligned MI test sessions. For preparing the input MI sessions, only tailored minimal data processing has been applied to avoid semantic loss in the client and therapist utterances \cite{DBLP:conf/iui/DessiHKRR20,9286431,kumar-etal-2023-visu}.

\begin{table}[t]
\caption{Source-Grounded MITI-Guided Prompt for Synthetic MI Session Generation}
\label{tab:generation_prompt}
\centering
\begin{tabular}{p{0.96\linewidth}}
\hline
\textbf{Prompt} \\
\hline
Consider you are a psychologist and linguist trained in MI. You are given an original MI session transcript from the training set. Generate a synthetic MI session that preserves the core MI therapeutic principles, including evocation, collaboration, respect for client autonomy, direction, empathy, nonjudgmental attitude, taking into account therapeutic context, client concern and motivational direction as in the original session. The therapist should use MI-consistent strategies such as open-ended questions, affirmations, reflective listening and summaries. The client language should naturally reflect the motivational orientation present in the source session, which may include Change Talk, Sustain Talk, Neutral Talk, or ambivalence. Do not copy the original transcript verbatim. Do not introduce unsupported diagnoses, treatment prescriptions, or unsafe clinical advice. Return only the generated synthetic MI dialogue. \textbf{Original MI session:} [SOURCE\_MI\_SESSION] \\
\hline
\end{tabular}
\end{table}

\subsection{Session-Level CT/ST/NT Annotation Protocol and Considerations}

To assess the reliability of the session-level CT/ST/NT annotation protocol, a shared pool of 15 MI sessions is independently annotated by three annotators: two psychologists and one domain expert. This shared pool is used to estimate  Inter-Annotator Agreement (IAA) and to examine whether the task involved meaningful subjectivity. Table~\ref{tab:iaa_shared_pool} shows the shared-pool annotation structure. The final adjudicated label was determined using majority agreement, with expert review applied in cases of disagreement. The resulting Fleiss'$\kappa$ indicated moderate agreement, supporting the interpretation that session-level CT/ST/NT annotation is a challenging but meaningful expert judgment task.

\begin{table}[t]
\caption{Shared-Pool Session-Level CT/ST/NT Annotations Used for IAA}
\label{tab:iaa_shared_pool}
\centering
\footnotesize
\setlength{\tabcolsep}{3pt}
\begin{tabular}{c |c|c|c|c}
\hline
\textbf{Transcript} &
\textbf{Expert}$_{\mathbf{1}}$ &
\textbf{Expert}$_{\mathbf{2}}$ &
\textbf{Domain} &
\textbf{Final} \\
\textbf{ID} &
\textbf{(CP, Primary)} &
\textbf{(CP)} &
\textbf{Expert} &
\textbf{Label} \\
\hline
3  & NT & NT & CT & \textbf{NT} \\
4  & NT & NT & ST & \textbf{NT} \\
6  & ST & ST & ST & \textbf{ST} \\
7  & CT & CT & CT & \textbf{CT} \\
8  & NT & NT & ST & \textbf{NT} \\
10 & ST & ST & ST & \textbf{ST} \\
11 & CT & CT & CT & \textbf{CT} \\
12 & NT & NT & ST & \textbf{NT} \\
13 & CT & CT & CT & \textbf{CT} \\
14 & NT & NT & ST & \textbf{NT} \\
27 & NT & NT & ST & \textbf{NT} \\
32 & ST & ST & ST & \textbf{ST} \\
44 & NT & NT & NT & \textbf{NT} \\
53 & NT & NT & NT & \textbf{NT} \\
57 & ST & ST & ST & \textbf{ST} \\
\hline
\end{tabular}

\vspace{1mm}
\footnotesize
\textbf{Note:} Expert$_1$ denotes the primary psychologist (CP) whose annotations are used as the ground-truth labels for the full dataset. Expert$_2$ denotes the second clinical psychologist and the Domain Expert denotes the MI/behavioral dialogue expert involved in the shared-pool reliability check. CT = \textbf{Change Talk}, ST = \textbf{Sustain Talk} and NT = \textbf{Neutral Talk}. The \textbf{Final Label} is determined through majority agreement, with expert review applied when disagreement occurs. Based on the three independent annotations, Fleiss'$\kappa$ = $0.58$, indicating \textbf{moderate} agreement. This pool size is consistent with shared-pool designs in prior MI coding reliability studies \cite{TANANA201643,hallgren2012computing}.
\end{table}

As per the general interpretation benchmarks \cite{landis1977measurement}, theoretically, the score of 0.41 to 0.60 is considered \textbf{Moderate}. However, from a practical standpoint, in psychological and behavioral annotation tasks, particularly those involving subjective, complex and imbalanced labels, even moderate agreement (Fleiss'$\kappa$) is widely regarded as acceptable/good due to the inherent difficulty and ambiguity involved. This perspective is supported by several studies in the literature \cite{TANANA201643,hallgren2012computing}, which highlight that Fleiss'$\kappa$ scores in this range are considered reasonable for multi-annotator agreement in MI coding tasks. 

While utterance-level labeling can often be more straightforward because a single utterance may clearly indicate CT, ST, or NT, session-level annotation requires a holistic view of the entire interaction to determine the overall therapeutic direction. This complexity arises because an utterance expressing ST, for example, may be preceded or followed by CT or other behavioral signals, reflecting ambivalence in the client’s position. Additionally, given that our study is the first to undertake evaluation at the session-level and the MI sessions used for the experiments are incomplete, the annotation task becomes increasingly challenging. This increased complexity contributes to more significant inter-annotator variability and further disagreements. Therefore, the score of 0.58 in our study aligns with established standards and is meaningful, given the complexity of session-level annotation and serves as evidence that session-level MI language annotation is a challenging task requiring expert judgment and careful interpretation.

In the annotation process, each MI session is assigned one dominant session-level label: CT, ST, or NT. Unlike utterance-level coding, where individual talk-turns can be labeled independently, session-level annotation requires judging the overall motivational orientation expressed across the full dialogue. A session is labeled CT when the dominant client language reflects movement toward change, including desire, ability, reasons, need, commitment, activation, or steps toward change. A session is labeled ST when the dominant client language favors maintaining the current behavior, expresses reluctance or resistance to change, or emphasizes reasons against change. A session is labeled NT when the session is primarily descriptive, informational, ambiguous, balanced, or lacks a clear dominant motivational direction. Because MI sessions often include mixed client language and ambivalence, annotators are instructed to consider the overall direction of the interaction rather than isolated utterances. The final session-level label therefore reflects the dominant motivational pattern across the session. The resulting annotations provide a resource for studying session-level MI interpretation and for evaluating the extent to which LLMs can approximate expert judgments in this setting. This analysis addresses \textbf{RQ1} by showing that session-level CT/ST/NT annotation can be constructed with moderate IAA and this level of agreement reflects the inherent ambiguity of the task since MI sessions routinely contain mixed motivational signals that require holistic judgment rather than talk-turn-level classification.

\subsection{Qualitative Inspection of LLM-Generated MI Sessions.}
Before using LLM-generated MI sessions as part of the resource development process, we conducted a qualitative inspection to examine whether the generated dialogues preserved plausible MI interactional characteristics. This inspection is not intended as a formal clinical validation or as a replacement for expert MITI coding. Rather, it is used to identify broad qualitative patterns in how different LLMs reproduced MI-style therapist behavior, client motivation, empathy, reflection and session structure. Tables~\ref{tab:session_inspection} and~\ref{tab:qualitative_patterns} summarize the observed patterns across selected generated MI sessions. Table~\ref{tab:session_inspection} includes the same 15 MI sessions that are used for the shared pool of IAA.  Overall, the qualitative inspection suggests that LLM-generated MI sessions can reproduce several surface-level MI characteristics, such as empathic tone, structured reflections and autonomy-supportive language. However, the observed patterns also indicate model-specific limitations, including flatter emotional engagement, overly procedural dialogue, or assumptions about client readiness. These findings support the use of LLM-generated MI sessions only as research artifacts for controlled analysis and resource development, rather than as clinically validated therapeutic material.

\begin{table*}[t]
\centering
\caption{Qualitative Inspection of LLM-Generated MI Sessions.} 
\begin{tabular}{c|c|c|c} \hline
\label{tab:session_inspection}
\textbf{Session ID} & \textbf{ChatGPT} & \textbf{Gemini} & \textbf{DeepSeek} \\ \hline
3 & \begin{tabular}[c]{@{}c@{}}Warm tone, values elicitation, \\ well structured reflections.\end{tabular} & \begin{tabular}[c]{@{}c@{}}Slightly flatter in tone, more \\ transactional, mild evocation.\end{tabular} & \begin{tabular}[c]{@{}c@{}}Strongest reflections, high  \\ evocation \&  emotional depth.\end{tabular} \\ \hline
4 &
  \begin{tabular}[c]{@{}c@{}}Structured \& motivational.  \\  Affirms client’s autonomy.\end{tabular} &
  \begin{tabular}[c]{@{}c@{}}Slightly scripted\\ but strong rapport.\end{tabular} &
  \begin{tabular}[c]{@{}c@{}}Deep reflections \&strong \\ emotional validation.\end{tabular} \\ \hline
6 &
  \begin{tabular}[c]{@{}c@{}}Good use of agenda setting  \\  \& emotion validation.\end{tabular} &
  \begin{tabular}[c]{@{}c@{}}More factual \&\\ surface-level.\end{tabular} &
  \begin{tabular}[c]{@{}c@{}}Deepest evocation  \\ \& values exploration.\end{tabular} \\ \hline
7 &
  \begin{tabular}[c]{@{}c@{}}Natural flow, affirming,  \\ risk/benefit exploration.\end{tabular} &
  \begin{tabular}[c]{@{}c@{}}Flatter emotionally, clear \\ summary statements.\end{tabular} &
  \begin{tabular}[c]{@{}c@{}}Best use of reflection \&  \\  structured commitment talk.\end{tabular} \\ \hline
8 &
  \begin{tabular}[c]{@{}c@{}}Gentle evocation, structured  \\ \&  affirming.\end{tabular} &
  \begin{tabular}[c]{@{}c@{}}Informational with\\ basic reflection.\end{tabular} &
  \begin{tabular}[c]{@{}c@{}}Best motivational structure \\  \&  values emphasis.\end{tabular} \\ \hline
10 &
  \begin{tabular}[c]{@{}c@{}}Warm, collaborative \& client-centered.\\ Strong change talk evocation.\end{tabular} &
  \begin{tabular}[c]{@{}c@{}}Less emotional depth, more  \\  structured. Emphasizes planning.\end{tabular} &
  \begin{tabular}[c]{@{}c@{}}Best MI consistency with reflection, \\ motivation \& structure.\end{tabular} \\ \hline
11 &
  \begin{tabular}[c]{@{}c@{}}Balanced tone, structured, supportive. \\ Agenda-setting effective.\end{tabular} &
  \begin{tabular}[c]{@{}c@{}}Mildly detached but  \\ well-organized  \& clear.\end{tabular} &
  \begin{tabular}[c]{@{}c@{}}Functional \& clear but  \\  emotionally  shallow.\end{tabular} \\ \hline
12 &
  \begin{tabular}[c]{@{}c@{}}Affirming, motivational \&  \\ structured. Focused on values.\end{tabular} &
  \begin{tabular}[c]{@{}c@{}}Relational but more \\ factual. Less reflection.\end{tabular} &
  \begin{tabular}[c]{@{}c@{}}Most emotionally attuned, with deep \\ reflection \& goal planning.\end{tabular} \\ \hline
13 &
  \begin{tabular}[c]{@{}c@{}}Supportive \& values-based.  \\ Strengthened client autonomy.\end{tabular} &
  \begin{tabular}[c]{@{}c@{}}Fact-driven, informational.  \\ Modest reflective work.\end{tabular} &
  \begin{tabular}[c]{@{}c@{}}Highly affirming \& emotionally \\ aligned with client.\end{tabular} \\ \hline
14 &
  \begin{tabular}[c]{@{}c@{}}Encourages planning\\ \& confidence-building.\end{tabular} &
  \begin{tabular}[c]{@{}c@{}}Action-oriented \& pragmatic. \\ Less affective tone.\end{tabular} &
  \begin{tabular}[c]{@{}c@{}}Best use of values,past  \\ success, \& motivational planning.\end{tabular} \\ \hline
27 &
  \begin{tabular}[c]{@{}c@{}}Balances values \& risk; \\ acknowledges emotion well.\end{tabular} &
  \begin{tabular}[c]{@{}c@{}}Slightly flat, \\ focuses on logistics.\end{tabular} &
  \begin{tabular}[c]{@{}c@{}}Reflective, respectful, values-based \\ decision exploration.\end{tabular} \\ \hline
32 &
  \begin{tabular}[c]{@{}c@{}}Reflective, affirms growth,  \\ plans behavior changes.\end{tabular} &
  \begin{tabular}[c]{@{}c@{}}Some evocation, but\\ still directive \& vague.\end{tabular} &
  \begin{tabular}[c]{@{}c@{}}Balanced emotional exploration  \\ \& reflection on future risk.\end{tabular} \\ \hline
44 &
  \begin{tabular}[c]{@{}c@{}}Affirming, motivational, \\ \& identity-linked.\end{tabular} &
  \begin{tabular}[c]{@{}c@{}}Procedural, less\\ reflective.\end{tabular} &
  \begin{tabular}[c]{@{}c@{}}Encouraging \& autonomy-supportive. \\ Evokes future goals.\end{tabular} \\ \hline
53 &
  \begin{tabular}[c]{@{}c@{}}Supportive \&values-driven, \\ encourages autonomy.\end{tabular} &
  \begin{tabular}[c]{@{}c@{}}Some support but \\ leans directive.\end{tabular} &
  \begin{tabular}[c]{@{}c@{}}Most autonomy-supportive \\ \& reflective.\end{tabular} \\ \hline
57 &
  \begin{tabular}[c]{@{}c@{}}Collaborative \& validation-rich.\\ Negotiates a plan.\end{tabular} &
  \begin{tabular}[c]{@{}c@{}}Rigid \& fact-based. \\ Mirrors original.\end{tabular} &
  \begin{tabular}[c]{@{}c@{}}Evocative, balanced \& empathetic. \\ Guides decision.\end{tabular} \\ \hline
\end{tabular}
\end{table*}

\begin{table*}
\centering
\caption{Summary of Observed Qualitative Patterns Across LLM-Generated MI Sessions.} 
\begin{tabular}{c|c|c|c} \hline
\label{tab:qualitative_patterns}
\textbf{Insights} & \textbf{ChatGPT} & \textbf{Gemini} & \textbf{DeepSeek} \\ \hline
Strengths &
  \begin{tabular}[c]{@{}c@{}}Emotionally attuned, strong structure, \\ affirmations, \&   collaborative tone\end{tabular} &
  \begin{tabular}[c]{@{}c@{}}Clear, polite, structured \\ communication; good summarization\end{tabular} &
  \begin{tabular}[c]{@{}c@{}}Highest MI fidelity deep empathy,  \\ reflection, values and evocation.\end{tabular} \\ \hline
Best At &
  \begin{tabular}[c]{@{}c@{}}Guiding client through evocation \& planning\\ using MI-consistent tools\end{tabular} &
  \begin{tabular}[c]{@{}c@{}}Providing factual support, basic\\ reflections maintaining flow\end{tabular} &
  \begin{tabular}[c]{@{}c@{}}Balancing emotional insight with  \\ structure; reframing resistance into motivation.\end{tabular} \\ \hline
Weaknesses &
  \begin{tabular}[c]{@{}c@{}}Slight tendency to become directive \\or overly structured in some sessions\end{tabular} &
  \begin{tabular}[c]{@{}c@{}}Often procedural, less emotionally \\ engaging or MI-evocative\end{tabular} &
  \begin{tabular}[c]{@{}c@{}}Occasionally verbose or \\ over-assuming  readiness.\end{tabular} \\ \hline
\end{tabular}
\end{table*}

\subsection{CT/ST/NT Preservation in LLM-Generated MI Sessions}

To examine whether LLM-generated MI sessions preserve the MI fidelity and contextual accuracy of the source sessions, we compared the expert CT/ST/NT annotation of each original MI session with the expert annotation assigned to its corresponding LLM-generated version. This analysis is different from the LLM-assisted annotation experiment: here, the goal is not to evaluate whether an LLM can annotate a session, but to assess whether an LLM-generated MI session maintains or shifts the session-level MI orientation of the original dialogue. Table~\ref{tab:preservation_generated_sessions} summarizes the CT/ST/NT preservation patterns across 97 source MI sessions. Gemini showed the highest overall preservation rate, maintaining the original session-level annotation in 80 out of 97 cases. DeepSeek preserved the original annotation in 61 cases, while ChatGPT preserved it in 53 cases. The drift patterns also differed across models. ChatGPT most frequently shifted NT sessions toward CT, suggesting a tendency to make generated sessions more change-oriented. DeepSeek preserved ST consistently but showed drift from CT to NT and from NT to ST. Gemini showed the strongest preservation across all three labels, although some NT sessions still shifted toward CT. This preservation analysis addresses \textbf{RQ2} by demonstrating that LLM-generated MI sessions do not uniformly preserve the motivational orientation of their source MI sessions and that drift is model-specific rather than random. That is ChatGPT systematically shifts neutral sessions toward CT, DeepSeek shifts CT toward NT, and Gemini shows the strongest preservation across all three labels.

\begin{table}[t]
\caption{CT/ST/NT Preservation Between Original and LLM-Generated MI Sessions}
\label{tab:preservation_generated_sessions}
\centering
\footnotesize
\setlength{\tabcolsep}{3pt}
\begin{tabular}{l|c|c|c}
\hline
\textbf{Metric} & \textbf{ChatGPT} & \textbf{DeepSeek} & \textbf{Gemini} \\
\hline
CT Preserved & 19/33 (57.6\%) & 16/33 (48.5\%) & 28/33 (84.8\%) \\
ST Preserved & 6/8 (75.0\%) & 8/8 (100.0\%) & 8/8 (100.0\%) \\
NT Preserved & 28/56 (50.0\%) & 37/56 (66.1\%) & 44/56 (78.6\%) \\ \hline
Overall Preservation & 53/97 (54.6\%) & 61/97 (62.9\%) & 80/97 (82.5\%) \\ \hline
Most Common Drift & NT$\rightarrow$CT (18) & CT$\rightarrow$NT (16) & NT$\rightarrow$CT (7) \\  \hline
\end{tabular}

\vspace{1mm}
\footnotesize
\textbf{Note:} Preservation indicates that the expert annotation of the LLM-generated MI session matched the expert annotation of the corresponding original MI session. CT = Change Talk, ST = Sustain Talk and NT = Neutral Talk. Drift patterns indicate the most frequent shift from the original session label to the generated session label.
\end{table}


\section{Session-level CT/ST/NT Annotation Experiments}
We evaluate whether contemporary LLMs can approximate expert-informed session-level CT/ST/NT annotations under two input settings. The goal is not to establish a fully automated MI assessment, but to examine the extent to which off-the-shelf LLMs can support session-level motivational interpretation and how sensitive they are to additional psychotherapy-context information. The rationale behind this experimental design is also to evaluate the impact of ambivalence due to input MI sessions and how it influences the reasoning ability of LLMs. This selection and setup make the experiments unique and challenging because, to the best of our knowledge, \textbf{this is among the first studies} to evaluate LLM-assisted CT/ST/NT annotation at the MI session-level. 

\subsection{Experimental Settings}
Experiment A represents the session-only setting. In this setting, the model receives only the MI session transcript and assigns one session-level CT/ST/NT annotation. This setting provides the baseline condition for evaluating whether LLMs can infer the dominant motivational orientation from the dialogue content alone.
Experiment B represents the quality-grounded setting. In this setting, the model receives both the MI session transcript and its MI quality label. The MI quality label is treated as contextual grounding about the therapeutic interaction, not as a target label. This experiment is designed as a context-sensitivity and bias analysis: if the quality label improves agreement with expert annotations, it may provide useful contextual grounding; if it reduces or inconsistently changes agreement, it may indicate shortcut reasoning or over-association between MI quality and CT/ST/NT annotations.

\subsection{Models and Evaluation Metrics}
We evaluated four contemporary LLMs: \textbf{Grok-3}, \textbf{DeepSeek},  \textbf{ChatGPT} and  \textbf{Gemini}. Each model is evaluated on the same held-out universal test set of MITI-informed and MISC-aligned MI sessions using the two prompt settings described in Table~\ref{tab:annotation_prompts}. The test set included 26 high-quality and 8 low-quality MI sessions. All models are required to return exactly one annotation for each session: CT, ST, or NT.
Model outputs are compared against the expert-informed session-level annotations.  We report accuracy, balanced accuracy, precision, recall and F1-score. Because the test set is small (n=34) and label distribution is imbalanced, balanced accuracy and F1-score are emphasized alongside raw accuracy. Given this sample size, observed differences across models should be interpreted as directional trends rather than statistically definitive benchmarks. These metrics are interpreted as agreement with expert session-level CT/ST/NT annotations rather than as evidence of clinical readiness.

\subsection{Prompt Designing for Experiments 1 and 2}
To evaluate LLM-assisted session-level CT/ST/NT annotation, we used two related prompt settings. In Experiment A, models received only the MI session transcript and used a definition-guided session-level annotation prompt. This prompt type is selected because the task requires domain-specific interpretation rather than generic text classification. By providing concise definitions of CT, ST and NT, the prompt gives each model the same conceptual grounding while still requiring the final label to be inferred from the full MI session.

For the quality-grounded setting in Experiment B, the same definition-guided annotation prompt is used with one additional input: the MI quality label. The MI quality label is provided only as contextual information about the therapeutic interaction. This setting is not intended solely to improve prediction; rather, it was designed to examine whether the quality of psychotherapy interaction provides useful contextual grounding or introduces bias in LLM-based interpretation of motivational language. In particular, the prompt explicitly cautioned models not to assume that high-quality MI implies CT or that low-quality MI implies ST. The two prompt settings are shown in Table~\ref{tab:annotation_prompts}.

\begin{table*}
\caption{Prompts for LLM-Assisted Session-Level CT/ST/NT annotation}
\label{tab:annotation_prompts}
\centering
\begin{tabular}{p{0.05\linewidth} p{0.10\linewidth} p{0.10\linewidth} p{0.72\linewidth}}
\hline
\textbf{No.} & \textbf{Experiment} & \textbf{Prompt Type} & \textbf{Prompt} \\
\hline
1 & Experiment A: Session-only setting & Definition-guided session-level annotation &
Consider you are a psychologist and linguist trained in MI. You are given the transcript of an MI session. Your task is to assign one session-level annotation from Change Talk (CT), Sustain Talk (ST), or Neutral Talk (NT). CT refers to client language indicating movement toward change, including desire, ability, reasons, need, commitment, activation, or steps toward change. ST refers to client language favoring maintenance of the current behavior, reluctance or resistance to change, or reasons against change. NT refers to session content that is mainly descriptive, informational, ambiguous, balanced, or does not clearly favor either change or sustainment. Base the annotation primarily on the session content and judge the dominant motivational orientation across the full dialogue rather than isolated utterances. Return only one exact label: Change Talk, Sustain Talk, or Neutral Talk. \textbf{MI session:} [MI\_SESSION] \\
\hline
2 & Experiment B: Quality-grounded setting & Quality-grounded definition-guided session-level annotation &
Consider you are a psychologist and linguist trained in MI. You are given the transcript of an MI session and its MI quality label. Your task is to assign one session-level annotation from Change Talk (CT), Sustain Talk (ST), or Neutral Talk (NT). CT refers to client language indicating movement toward change, including desire, ability, reasons, need, commitment, activation, or steps toward change. ST refers to client language favoring maintenance of the current behavior, reluctance or resistance to change, or reasons against change. NT refers to session content that is mainly descriptive, informational, ambiguous, balanced, or does not clearly favor either change or sustainment. Use the MI session as the primary basis for annotation. The MI quality label is provided only as contextual information about the therapeutic interaction. Do not assume that high-quality MI implies CT or that low-quality MI implies ST. Do not infer the motivational language label from the MI quality label alone. Judge the dominant motivational orientation across the full dialogue rather than isolated utterances. Return only one exact label: Change Talk, Sustain Talk, or Neutral Talk. \textbf{MI quality:} [MI\_QUALITY]. \textbf{MI session:} [MI\_SESSION] \\
\hline
\end{tabular}
\end{table*}

\section{Results and Discussion}

Table~\ref{metrics} summarizes model performance across the two experimental settings. In \textbf{Experiment A}, where models received only the MI session transcript, the best overall F1-score is obtained by Grok-3, followed closely by DeepSeek. However, all models showed only modest agreement with expert-informed session-level CT/ST/NT annotations. This indicates that even when models are given explicit definitions of CT, ST and NT, identifying the dominant session-level annotation remains challenging.

In \textbf{Experiment B}, adding MI quality as contextual information did not consistently improve performance. ChatGPT and Grok-3 showed clear drops in F1-score compared with the session-only setting, while DeepSeek showed a smaller reduction in F1-score but a slight increase in balanced accuracy. Gemini showed higher raw accuracy in the quality-grounded setting, but its F1-score remained similar to the session-only setting, suggesting that the improvement in accuracy may be affected by the underlying label distribution. Overall, these results indicate that MI quality information influences model behavior but does not provide consistently reliable contextual grounding for session-level CT/ST/NT annotation.

\begin{table*}[t]
\centering
\caption{Performance of LLMs for Session-Level CT/ST/NT Annotation.} 
\begin{tabular}{c|c|c|c|c|c|c} \hline
\label{metrics}
\textbf{LLM} &  \textbf{Experiment} & \textbf{Acc.} & \textbf{Bal. Acc.} & \textbf{Precision} & \textbf{Recall} & \textbf{F1-Score} \\ \hline
\multirow{2}{*}{\textbf{ChatGPT}}  & A & 47.06 & 43.94 & 45.79 & 43.94 & 41.19 \\ 
                          & B & 29.41 & 31.92 & 30.58 & 31.92 & 28.77 \\ \hline
\multirow{2}{*}{\textbf{Gemini}}   & A & 41.18 & 39.29 & 37.91 & 39.29 & 35.35 \\
                          & B & \textbf{55.88} & 41.03 & 33.01 & 41.03 & 34.92 \\ \hline
\multirow{2}{*}{\textbf{DeepSeek}} & A & 50.00 & 55.19 & 46.92 & 55.19 & \textbf{48.77} \\ 
                          & B & 47.06 & \textbf{57.69} & 47.62 & \textbf{57.69} & 45.85 \\ \hline
\multirow{2}{*}{\textbf{Grok-3}}    & A & 52.94 & 52.69 & \textbf{50.00} & 52.69 & 49.80 \\ 
                          & B & 38.24 & 41.79 & 37.24 & 41.79 & 35.59 \\ \hline
\end{tabular}
\end{table*}
Although Table~\ref{metrics} reports aggregated performance across all MI sessions, we observed qualitative variability in model behavior across individual sessions. This variability likely reflects differences in session length, client engagement, degree of ambivalence and MI adherence. Such variation further supports the view that session-level CT/ST/NT annotation is not a simple label-mapping task, but a context-sensitive interpretation problem requiring integration of evidence across the full dialogue. These aggregate results address \textbf{RQ3} by showing that LLMs achieve only modest agreement with expert session-level CT/ST/NT annotations and that adding MI quality context does not consistently improve annotation performance.

To assess whether observed performance differences across models are statistically meaningful, we applied McNemar's exact test \cite{mcnemar1947note,fagerland2013mcnemar} to all pairwise model comparisons in both experimental settings. McNemar's test evaluates whether the pattern of correct and incorrect predictions differs significantly between two classifiers on the same test set. Across all comparisons in Experiments 1 and 2, no pairwise difference reached statistical significance (all $p > 0.05$). This reconfirms that the F1 differences reported in Table~\ref{metrics} reflect directional trends rather than reliable performance rankings, a finding consistent with the small test set size (n=34) and the inherent subjectivity of session-level MI annotation. That is, these results suggest that the performance ceiling observed is model-agnostic and task-difficulty-specific. 

\subsection{Understanding LLM Behavior through Session-Level Deviation Plots}
\begin{figure*}[t]
\centering
\includegraphics[width=7in, keepaspectratio]{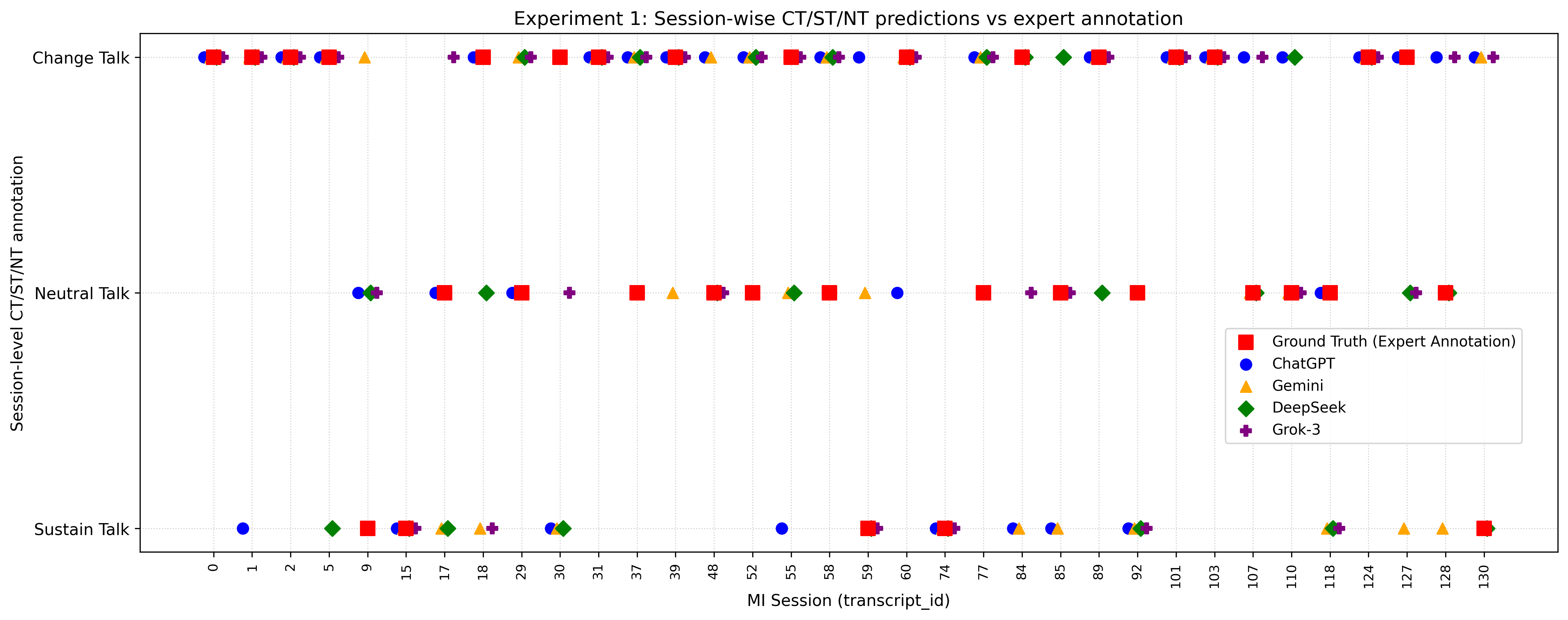}
\caption{Session-level deviation plot of LLM predictions against expert CT/ST/NT annotations in Experiment A.} 
\label{fig1}
\end{figure*}

\begin{figure*}
\centering
\includegraphics[width=7in, keepaspectratio]{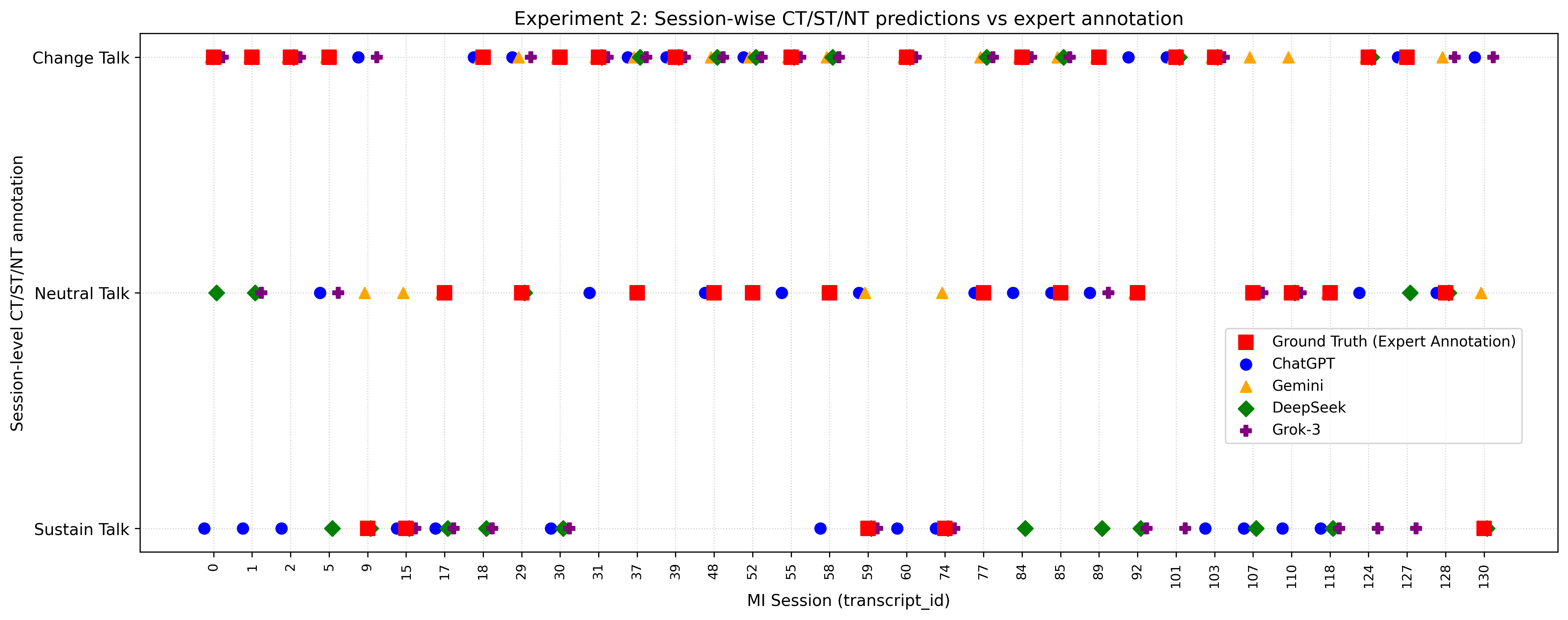}
\caption{Session-level deviation plot of LLM predictions against expert CT/ST/NT annotations in Experiment B.} 
\label{fig2}
\end{figure*}

To further understand the LLM's performance at a fine-grained level, we performed studies to identify patterns in LLMs related to Experiments 1 and 2. This analysis helps identify systematic deviation patterns that are not visible in summary scores alone. Fig.~\ref{fig1} and Fig.~\ref{fig2} visualize session-wise deviations between expert annotations and LLM predictions.

In the \textbf{session-only setting}, several models show a tendency to over-predict \textbf{CT}, particularly for sessions annotated as \textbf{NT}, suggesting difficulty in distinguishing neutral or ambiguous motivational notion from change-oriented language. ST sessions are consistently under-predicted across all models, and sessions containing mixed motivational signals receive unstable labels across models, reflecting ambivalence as the primary driver of annotation disagreement. 

In the \textbf{quality-grounded setting}, prediction behavior changes noticeably: \textbf{ChatGPT} shifts toward more \textbf{ST/NT} predictions, while \textbf{Gemini} shows a stronger tendency to predict \textbf{CT} and rarely predicts \textbf{ST}. \textbf{DeepSeek} appears comparatively more stable across both settings. These patterns support the aggregate results by showing that model errors are not uniformly distributed but instead reflect systematic label-level tendencies and sensitivity to added \textbf{MI quality context}. For instance, Table~\ref{shortcut_bias} provides a concrete instance of this pattern, showing how three models shift to CT in \textbf{Experiment B} solely upon receiving a high-quality MI cue, despite the session being annotated as NT, directly illustrating the shortcut bias addressing \textbf{RQ4}.

\begin{table}[h]
\centering
\caption{Illustrative example of shortcut bias in model predictions 
for MI Session ID 85 across Experiments 1 and 2.}
\label{shortcut_bias}
\begin{tabular}{ll|l}
\hline
\textbf{Model} & \textbf{Experiment A} & \textbf{Experiment B} \\
\hline
Transcript ID & 85 & 85 \\
Ground Truth & NT & NT \\
MI Quality Cue & -- & High Quality \\
\hline
ChatGPT & ST & NT \\
Gemini & ST & \textbf{CT} \\
DeepSeek & \textbf{CT} & \textbf{CT} \\
Grok-3 & NT & \textbf{CT} \\ 
\hline
\multicolumn{3}{p{0.85\columnwidth}}{\small \textit{Observation:Adding a high-quality 
MI cue increases CT predictions from 1 to 3 out of 4 models.}}\\
\hline
\end{tabular}
\end{table}

This finding is important because MI quality and CT/ST/NT orientation are related but not equivalent constructs. High-quality MI does not necessarily imply CT and low-quality MI does not necessarily imply ST. A high-quality MI session may still contain client ambivalence or sustainment, while a low-quality MI session may still include client movement toward change. Therefore, the quality-grounded setting should be interpreted as a context-sensitivity and bias analysis rather than as a straightforward improvement condition. The decline observed for some models suggests that contextual clinical metadata can encourage shortcut reasoning, even when the prompt explicitly cautions against inferring the annotation from MI quality alone. These patterns address \textbf{RQ4} by showing that MI quality information does not function as reliable contextual grounding for session-level annotation, instead, it introduces systematic shortcut reasoning, with models over-associating high-quality MI with CT and low-quality MI with ST even when the prompt explicitly cautions against this inference. This finding holds across the deviation analysis and the aggregate metrics, and is most pronounced in ChatGPT and Grok-3.
For sensitive domains such as psychotherapy, this suggests that prompt design should be evaluated not only for performance gains but also for whether added context distorts the model’s reasoning pattern, leading to semantic drift. These results also contextualize the moderate IAA observed in the expert annotation pool.  The task is difficult not only for LLMs but also for human experts because MI sessions often contain mixed motivational signals, therapist influence and shifts in client position over time. The findings suggest that current models are not reliable enough for autonomous session-level MI assessment, but they may still be useful as assistive tools within human-in-the-loop workflows, such as prioritizing sessions for review, supporting exploratory analysis, or generating annotations for expert verification. 

\section{Conclusion and Future Work}
This paper introduced AnnoMI-STaR and a session-level CT/ST/NT annotation protocol for MI dialogues, and used this resource to evaluate LLMs in two complementary roles: as generators of MI sessions and as session-level annotators. Findings across both roles point in the same direction: current off-the-shelf LLMs engage with MI content at a surface level but do not reliably capture the motivational orientation that defines the clinical value of these dialogues.
On the generation side, motivational orientation is not consistently preserved. Gemini retains the source session's CT/ST/NT label in 82.5\% of generated sessions, but ChatGPT does so in only 54.6\%, with a marked tendency to shift neutral sessions toward CT. This drift is not random noise, but it reflects systematic model-specific tendencies that should be accounted for whenever LLM-generated MI dialogues are used as research or training data. On the annotation side, the best F1 score across four models and two experimental conditions is 49.80. This result should be read alongside the moderate IAA among human experts ($\kappa = 0.58$): session-level MI annotation is a hard task for everyone, and the LLM ceiling reflects task difficulty as much as model limitation. What is more concerning is what happens when MI quality as domain knowledge information is added to the prompt. Rather than improving agreement, it reduces it for ChatGPT and Grok-3 and produces inconsistent effects across all four models. The pattern suggests that models over-associate high MI quality with CT and low quality with ST, short-circuiting the motivational reasoning the task actually requires. This shortcut bias persists even when the prompt explicitly cautions against it. This is a finding that should give pause to anyone designing clinical NLP systems that incorporate structured metadata. Taken together, these results do not argue that LLMs are less useful for MI analysis. They argue for a specific and bounded role: assisting trained annotators rather than replacing them, prioritising sessions for expert review, or generating candidate labels for verification. Used within a human-in-the-loop workflow, the models evaluated here could reduce annotation burden without removing the clinical judgment the task requires.

Future work will extend this evaluation in three directions. First, a broader model comparison including open-source and fine-tuned alternatives such as LLaMA-3, Mistral, etc., fine-tuned on MITI-coded MI sessions would establish whether the performance ceiling observed here is specific to general-purpose LLMs or reflects a more fundamental task constraint. Second, knowledge-grounded prompting strategies, incorporating structured MITI concepts rather than summary quality via retrieval-augmented generation over the MITI code labels, may provide more useful contextual grounding without the shortcut bias introduced by quality metadata \cite{9866735}. Third, expanding the annotated dataset beyond AnnoMI, including the BiMISC corpus and sessions from diverse therapeutic contexts, would test whether the annotation protocol and the observed LLM limitations generalize across languages and populations.

\section{Limitations}

This study also has some limitations. First, the experiments are based on a relatively small number of MI sessions from AnnoMI. Although AnnoMI is an established expert-annotated resource, the size and domain specificity of the dataset limit the generalizability of the findings to other counseling settings, populations, or therapeutic modalities. Second, session-level CT/ST/NT annotation is inherently subjective because full MI sessions often contain mixed motivational signals, ambivalence and shifts in client orientation. The moderate IAA observed in this study reflects this complexity and suggests that expert disagreement is part of the task rather than merely an annotation flaw. Third, the LLM evaluation used only a limited number of contemporary models and prompt settings. The results should therefore be interpreted as an initial feasibility and bias-sensitivity analysis rather than a definitive benchmark. Fourth, the quality-grounded setting uses MI quality as contextual information, but the relationship between MI quality and CT/ST/NT orientation is not deterministic. This makes the setting useful for studying contextual grounding and shortcut bias, but it also requires cautious interpretation. No claims are made regarding clinical effectiveness or readiness for autonomous deployment.

\section{Ethical Considerations and Clinical Safety}

The use of LLMs in psychotherapy-related research requires careful attention to safety, interpretability and misuse. This study is limited to post-session research analysis and does not involve autonomous therapeutic interaction or real-time clinical decision-making. All LLM outputs are treated as research artifacts that require expert interpretation and should not be used as substitutes for trained clinical judgment.

The dataset used in this study consists of previously anonymized MI dialogues and no new patient data are collected. The LLM-generated MI sessions are used only for controlled resource development and qualitative inspection. Similarly, the LLM-assisted CT/ST/NT annotations are intended to study model behavior and agreement with expert-informed labels, not to provide clinical diagnoses, treatment recommendations, or therapeutic feedback.

A central ethical concern highlighted by this study is the risk of over-reliance on contextual metadata. The quality-grounded setting shows that adding MI quality information can influence model outputs and may introduce shortcut bias. This reinforces the need for transparency, human oversight and careful validation before LLM-based annotation tools are used in sensitive behavioral health contexts.

\bibliographystyle{IEEEtran}
\bibliography{biblio}

\end{document}